\documentclass[letterpaper]{article}
\usepackage[preprint]{aaai2027}
\usepackage[hyphens]{url}
\usepackage{graphicx}
\usepackage{natbib}
\usepackage{caption}
\usepackage{amsmath}

\usepackage{booktabs}
\usepackage{colortbl}
\usepackage{pifont}
\usepackage{algorithm}
\usepackage{algorithmic}
\newcommand{\cmark}{\ding{51}}
\newcommand{\xmark}{\ding{55}}

\title{KFCAvatar: Training-Free Keyframe Control for Talking Avatar Generation}
\author{\mdseries Yu Zhang, Yuwang Wang\thanks{Corresponding authors.},
Zhiping Qiu, Jianhua Tao, Honglei Guo\footnotemark[1], Tao Yu}
\affiliations{Tsinghua University\\
{\small\texttt{zhang-yu21@mails.tsinghua.edu.cn},
\texttt{wang-yuwang@tsinghua.edu.cn}\textsuperscript{*},
\texttt{guohonglei@mail.tsinghua.edu.cn}\textsuperscript{*}}}

\begin{document}
\AddToHookNext{cmd/@maketitle/after}{%
    \par\vspace{-21pt}\noindent
    \begin{minipage}{\textwidth}
        \centering
        \includegraphics[width=\linewidth]{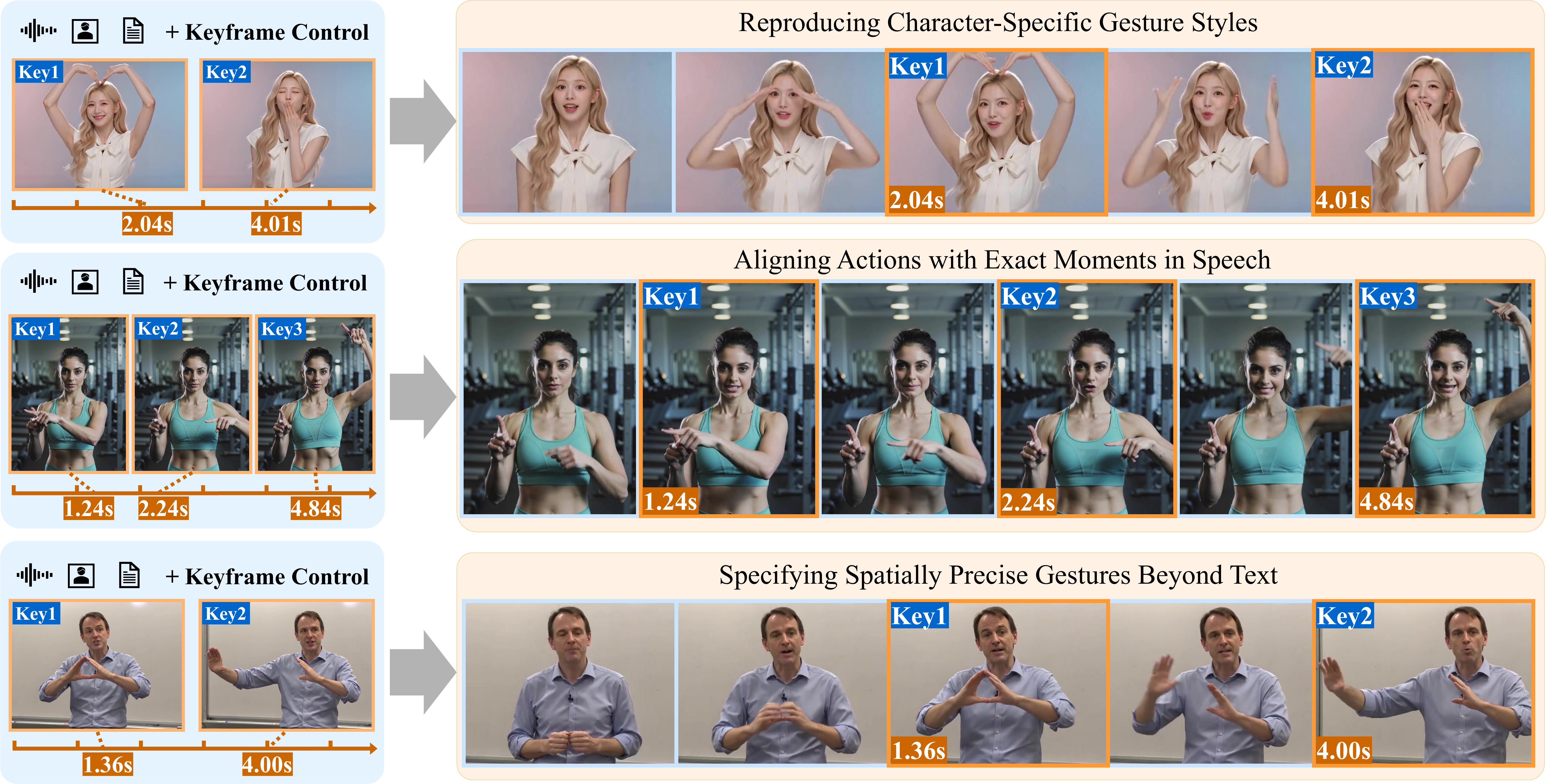}
        \captionof{figure}{KFCAvatar uses timestamped keyframes to reproduce personalized signature actions, synchronize demonstration motions with spoken cues, and precisely control gestures or postures that are difficult to specify with text alone.}
        \label{fig:teaser}
    \end{minipage}\par\vspace{16pt}
}
\maketitle

\begin{abstract}
Audio-driven co-speech avatar generation has achieved impressive visual
quality, yet existing methods lack frame-level spatiotemporal control over body
motion. In particular, text instructions cannot precisely specify fine-grained
poses or align them with exact timestamps. To address this limitation, we
introduce \textbf{KFCAvatar}, a training-free framework that enables
timestamped keyframe control for existing audio-driven avatar models.
Given a reference image and sparse keyframes, KFCAvatar first 
constructs a dense pseudo-video motion prior through 
pose interpolation and pose-conditioned video generation.
It then employs Keyframe-Anchored Directional Sampling, which
locally steers the model's denoising direction toward the prior around each
target timestamp. This mechanism improves keyframe fidelity and temporal
alignment while preserving smooth transitions, visual quality, and audio
synchronization. This modular design allows KFCAvatar to combine different
motion priors with existing avatar backbones without retraining. Experiments on
a dedicated benchmark demonstrate that KFCAvatar substantially improves the
keyframe controllability of existing audio-driven avatar models while
maintaining high visual quality and accurate lip synchronization.
\end{abstract}

\section{Introduction}

Diffusion models have rapidly advanced audio-driven talking avatar generation.
Given a reference portrait and driving audio, often together with a text prompt,
recent systems can synthesize high-fidelity videos with strong identity
preservation, natural body motion, and accurate lip
synchronization~\cite{lin2025omnihuman1,chen2025hunyuanvideoavatar,gan2025omniavatar}.
High-quality synthesis alone, however, is insufficient for content creation.
Creators often need directorial control over body actions, such as making a
virtual presenter point to an object, perform a signature gesture, or assume a
demonstration pose at a particular moment. These scenarios require control over
both \emph{what} action appears and \emph{when} it occurs.

Existing control interfaces remain limited in two respects. First, temporal
control is imprecise. A global prompt cannot bind an action to a particular
moment. Enhanced text guidance provides interval-level semantic control, but
cannot specify an exact visual state at a
timestamp~\cite{nazarieh2026syncdreamer,peng2026actavatar}. Second, spatial
control is ambiguous. An instruction such as ''perform a greeting'' cannot
uniquely determine the hand configuration, body orientation, gesture amplitude,
or character-specific style. Complete pose sequences resolve much of this
ambiguity through structural control~\cite{meng2025echomimicv2,cui2025hallo4},
but require users to obtain or author an entire trajectory and constrain motion
for which precise control is unnecessary. Thus, a lightweight interface
providing both spatial and temporal specification remains missing.

To bridge this gap, we formulate \textbf{timestamped keyframe-controlled
talking avatar generation}. As shown in Fig.~\ref{fig:teaser}, given a
reference image, driving audio, text prompt, and a small number of target action
keyframes paired with arbitrary timestamps, the goal is to reproduce each
designated action state at its requested moment while synthesizing the remaining
motion under the audio condition. Creators specify only the moments that matter,
leaving the avatar model to synthesize natural transitions between them,
audio-synchronized lip movements, and other visual details. 

Existing controllable avatar methods typically rely on task-specific data and
costly training~\cite{cui2025hallo4,zhang2026interactavatar}, making them
difficult to adapt to rapidly evolving audio-driven backbones. A training-free
approach that equips existing avatar models with timestamped keyframe control is
therefore needed. Realizing such an approach presents two challenges. First,
sparse keyframes provide only isolated visual states and leave the motion
between them undefined, whereas avatar models must generate temporally
continuous video. Second, these visual constraints must be injected without
disrupting the backbone's ability to synthesize natural body motion and
audio-synchronized lip dynamics. To address these challenges, we propose
\textbf{KFCAvatar}, a two-stage framework for introducing timestamped keyframe
control into frozen audio-driven avatar models.

First, we construct a \emph{Pose-Interpolated Pseudo-Video Prior}. We
extract 2D poses from the reference image and target keyframes, interpolate them
according to their timestamps, and drive a frozen pose-conditioned human video
generator~\cite{jiang2025vace}. This produces the prior from sparse visual
anchors while preserving the designated actions and their temporal order.
Because the pseudo-video may exhibit unnatural motion and visual
artifacts while lacking lip-motion information, we use it only as an
intermediate structural prior rather than the final avatar video.

Second, we transfer the keyframe constraints into a frozen audio-driven avatar
model through \emph{Keyframe-Anchored Directional Sampling}. Following
SDEdit~\cite{meng2022sdedit}, we perturb the pseudo-video to initialize
audio-conditioned denoising. During the structure-forming stages, a
prior-derived reference direction is combined with the avatar model's native
direction using keyframe-centered temporal weights. This anchors each
designated action at its exact timestamp, while the backbone generates natural
motion, appearance details, and audio-synchronized facial dynamics in the
remaining frames.

KFCAvatar modifies only the sampling process and requires neither parameter
updates nor per-sample optimization. By decoupling motion-prior construction
from audio-driven synthesis, it can combine different visual priors with
different avatar backbones. Beyond sparse keyframes, the same mechanism can
also accommodate denser visual references. Experiments on our dedicated
benchmark across three representative backbones demonstrate improved keyframe
control while preserving overall generation quality, validating the
framework's plug-and-play capability.

In summary, our contributions are threefold:
\begin{itemize}
\item We formulate \textbf{timestamped keyframe-controlled talking avatar
generation}, introducing a lightweight interface for specifying visual action
states at arbitrary moments without requiring a complete motion trajectory.

\item We propose \textbf{KFCAvatar}, a training-free framework that constructs
a Pose-Interpolated Pseudo-Video Prior from sparse timestamped keyframes and
transfers its constraints into frozen audio-driven avatar models through
Keyframe-Anchored Directional Sampling.

\item We establish a dedicated evaluation benchmark. Experiments across three
representative avatar backbones demonstrate consistent improvements in
keyframe reproduction, action execution, and temporal accuracy while preserving
overall visual quality and audio--visual synchronization.
\end{itemize}

\begin{figure*}[t]
    \centering
    \includegraphics[width=0.98\textwidth]{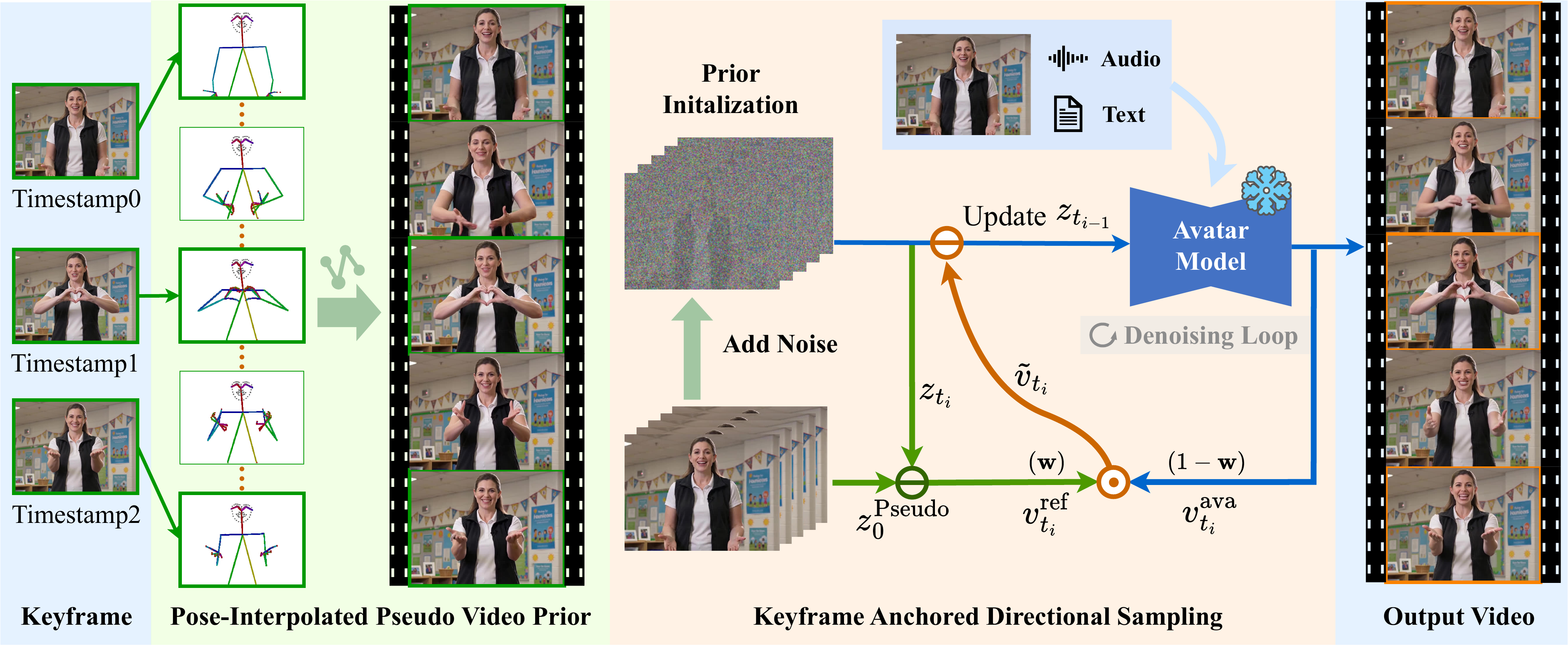}
    \caption{
        Overview of KFCAvatar.
        Inputs comprise an identity image, driving audio, a text prompt, and
        timestamped keyframes.
        Stage 1 constructs a Pose-Interpolated Pseudo-Video Prior; Stage 2
        transfers its constraints to a frozen audio-driven avatar through
        Keyframe-Anchored Directional Sampling, producing the controlled output
        video.
    }
    \label{fig:pipeline}
\end{figure*}

\section{Related Work}
\label{sec:related_work}
\subsection{Controllable Talking Avatar Generation}
\label{sec:rw_talking_avatar}

With the rapid development of large-scale video diffusion models, recent
approaches increasingly incorporate audio conditioning into pretrained video
generators, enabling high-quality half- and full-body avatar
generation~\cite{lin2025omnihuman1,chen2025hunyuanvideoavatar,gan2025omniavatar,yang2025infinitetalk,gao2025wans2v}. 
As generation quality improves, recent research has increasingly shifted
toward more controllable avatar performance. ActAvatar and SyncDreamer use
structured action descriptions to improve adherence to temporally localized
text instructions~\cite{peng2026actavatar,nazarieh2026syncdreamer}.
EchoMimicV2 and Hallo4 condition on full pose sequences for direct body-motion
control~\cite{meng2025echomimicv2,cui2025hallo4}. InterActHuman supports
multi-person interaction, while InteractAvatar and OmniShow introduce
object-related conditions for human--object interaction
generation~\cite{wang2026interacthuman,zhang2026interactavatar,zhou2026omnishow}.
Gloria uses additional identity anchor images, whereas Avatar V and TAVR use
short reference videos to preserve character appearance or motion
style~\cite{yang2026gloria,liang2026avatarv,guo2026tavr}.

Existing action-control paradigms therefore rely either on spatially ambiguous text or on dense motion conditions that are cumbersome to construct. In contrast, we formulate \emph{timestamped keyframe-controlled talking avatar generation}, which uses only a few visual keyframes to specify exact action states at arbitrary timestamps, enabling lightweight and flexible frame-level control.

\subsection{Training-Free Prior Injection for Video Generation}
\label{sec:rw_training_free_control}

Training-free prior injection steers frozen diffusion or flow models during
sampling with external observations or spatiotemporal priors, avoiding
parameter updates and architecture-specific control training.

One line of research uses sparse visual references to guide generation. SDEdit and RePaint use
corrupted references or repeatedly restore known
content~\cite{meng2022sdedit,lugmayr2022repaint}. Subsequent methods exploit
bidirectional generation or structural guidance to infer content between
boundary images or
keyframes~\cite{feng2024trf,yang2025vibidsampler,wang2025generativeinbetweening,zhu2025fcvg}.
Frame Guidance further supports arbitrary RGB or structural anchors through
latent optimization~\cite{jang2025frameguidance}. However, isolated anchors
convey limited long-range non-rigid motion, while repeated optimization can be
costly. Another line injects denser motion priors. Training-free video methods introduce
motion representations, layout plans, structured noise, or proxy videos into
pretrained generators~\cite{ling2025motionclone,hou2025camtrol,li2025videomsg}.
A representative method, Time-to-Move~\cite{singer2025timetomove}, refines a
complete but coarse warped video using dual-clock sampling. However, it requires
dense inputs and mask construction and does not support precise keyframe
control.

Existing training-free methods do not support sparse timestamped
keyframe control for audio-driven avatars. KFCAvatar fills this gap without
retraining the underlying avatar model.

\section{Task Formulation}
\label{sec:task_formulation}

We study \emph{timestamped keyframe-controlled co-speech avatar generation}.
Given an identity reference image $I_0$ (also used as the initial frame at
index $0$), a driving audio clip $A$, and a text prompt $T$, the user
additionally specifies a set of $K$ timestamped visual keyframes:
\begin{equation}
    \mathcal{K}
    =
    \left\{
        (\tau_k, I_k)
    \right\}_{k=1}^{K},
\end{equation}
where $I_k$ denotes the $k$-th action keyframe and $\tau_k$ specifies its
target frame index. The goal is to synthesize a video $\mathcal{V}$ comprising
$N$ frames:
\begin{equation}
    \mathcal{V}
    =
    \mathcal{F}
    \left(
        I_0,
        A,
        T,
        \mathcal{K}
    \right)
    =
    \left\{
        V_n
    \right\}_{n=0}^{N-1},
\end{equation}
where $V_n$ denotes the generated frame at index $n$. Each keyframe should be faithfully reproduced at its target timestamp, while the remaining frames are natural and coherent and the resulting avatar preserves identity and accurate lip synchronization.
A target image specifies the visual state of an action, including body pose,
hand configuration, and relevant appearance cues. The generated mouth shape
may differ from the target image to match the driving audio.

\section{Method}
\label{sec:method}

We introduce \textbf{KFCAvatar}, a training-free framework that decouples
motion-prior construction from audio-driven avatar synthesis.
As illustrated in Fig.~\ref{fig:pipeline}, we first construct a
\emph{Pose-Interpolated Pseudo-Video Prior} from the sparse timestamped
keyframes using pose interpolation and a frozen controllable video generator.
We then inject this prior into a frozen audio-driven avatar model through
\emph{Keyframe-Anchored Directional Sampling}, which combines prior-based
trajectory initialization with keyframe-centered velocity guidance.

\subsection{Pose-Interpolated Pseudo-Video Prior}
\label{sec:pseudo_video_prior}

The input keyframes specify the desired visual states only at several
timestamps and leave the intermediate trajectory undefined.
We use whole-body pose as a structural bridge between these discrete anchors,
taking advantage of the mature pose-control capabilities of existing
human-centric video generators.
Given the identity image $I_0$ and timestamped action keyframes
$\mathcal{K}=\{(\tau_k,I_k)\}_{k=1}^{K}$, a frozen pose estimator
$\mathcal{E}_{\mathrm{pose}}$ extracts their corresponding poses:
\begin{equation}
    Q_k
    =
    \mathcal{E}_{\mathrm{pose}}(I_k),
    \qquad
    k=0,\ldots,K,
\end{equation}
where $Q_0$ is extracted from the identity image $I_0$.

We then interpolate between adjacent pose anchors according to their target timestamps. 
Specifically, using the root joint of each DWPose skeleton as the spatial reference, 
we smoothly interpolate the relative rotation angles of corresponding skeletal limbs:

\begin{equation}
    Q_{0:N-1}
    =
    \mathcal{I}_{\mathrm{pose}}
    \left(
        \left\{(0,Q_0)\right\}
        \cup
        \left\{
            (\tau_k,Q_k)
        \right\}_{k=1}^{K}
    \right).
    \label{eq:pose_interpolation}
\end{equation}
The resulting pose sequence contains a structural condition for every output frame,
with each target pose placed at its designated timestamp.

We provide the identity image, interpolated pose sequence, timestamped RGB
keyframes, and text prompt to a frozen pose-controllable video generator:
\begin{equation}
    \mathcal{V}^{\mathrm{p}}
    =
    \mathcal{G}_{\mathrm{prior}}
    \left(
        I_0,
        Q_{0:N-1},
        \mathcal{K},
        T
    \right).
    \label{eq:pseudo_video_generation}
\end{equation}
In our implementation, $\mathcal{E}_{\mathrm{pose}}$ and
$\mathcal{G}_{\mathrm{prior}}$ are instantiated with
DWPose~\cite{yang2023dwpose} and
VACE-1.3B~\cite{jiang2025vace}, respectively.

The resulting prior $\mathcal{V}^{\mathrm{p}}$ provides a temporally complete
candidate trajectory carrying the target actions and their timestamps.
However, 2D pose interpolation may produce inaccurate or rigid motion, while
pose-conditioned generation may introduce identity drift and visual artifacts.
Moreover, because the prior is generated by a silent pose-conditioned model,
it contains no speech-driven lip motion. 
\subsection{Keyframe-Anchored Directional Sampling}
\label{sec:directional_sampling}

\begin{table*}[t]
    \centering
    {
    \small
    \setlength{\tabcolsep}{2.0pt}
    \begin{tabular}{@{}lc cc cc cc c ccccc@{}}
        \toprule
        & & \multicolumn{2}{c}{Distribution}
        & \multicolumn{2}{c}{Visual Quality}
        & \multicolumn{2}{c}{A/V Sync}
        & \multicolumn{1}{c}{KF Fidelity}
        & \multicolumn{5}{c}{Action Evaluation} \\
        \cmidrule(lr){3-4}\cmidrule(lr){5-6}\cmidrule(lr){7-8}
        \cmidrule(lr){9-9}\cmidrule(lr){10-14}
        Method & Keyframe
        & FID$\downarrow$ & FVD$\downarrow$
        & IQA$\uparrow$ & ASE$\uparrow$
        & Sync-C$\uparrow$ & Sync-D$\downarrow$
        & KF-LPIPS$\downarrow$
        & AO$\uparrow$ & AQ$\uparrow$ & TN$\uparrow$
        & HC$\uparrow$ & TC$\uparrow$ \\
        \midrule
        \multicolumn{14}{l}{\textit{Text-guided avatar models}} \\
        Wan-S2V & \xmark
        & 43.445 & 677.381 & 4.939 & 3.814 & 5.948 & 6.761
        & 0.349 & 0.686 & 5.853 & 7.039 & 9.314 & 2.093 \\
        HY-Avatar & \xmark
        & 46.039 & 476.116 & 4.943 & 3.866 & 7.400 & 8.478
        & 0.341 & 0.812 & 6.697 & 7.880 & 9.340 & 7.631 \\
        StableAvatar & \xmark
        & 49.880 & 636.674 & 4.954 & 3.895 & 3.413 & 9.519
        & 0.224 & 0.278 & 2.239 & 7.539 & 9.102 & 2.688 \\
        \midrule
        \multicolumn{14}{l}{\textit{Constructed keyframe baselines}} \\
        EchoMimicV3-Stitching & \cmark
        & \cellcolor{black!10}19.538 & 306.633 & 4.970 & 4.038 & 5.588 & 9.554
        & 0.074 & 0.960 & 8.767
        & \cellcolor{black!10}8.631
        & \cellcolor{black!10}9.615
        & \cellcolor{black!10}9.327 \\
        VACE+X-Dub & \cmark
        & 20.743 & 302.573 & 4.961 & 3.945 & 6.139 & 7.149
        & \cellcolor{black!10}0.054 & 0.954 & 8.697 & 8.529 & 9.539 & 9.200 \\
        \midrule
        \multicolumn{14}{l}{\textit{Training-free enhancement of avatar backbones}} \\
        EchoMimicV3 & \xmark
        & 47.561 & 649.779
        & \cellcolor{black!10}\textbf{4.979}
        & \cellcolor{black!10}\textbf{4.043}
        & \textbf{5.627} & 9.470
        & 0.236 & 0.362 & 2.853 & 7.833 & 9.294 & 3.428 \\
        EchoMimicV3+Ours & \cmark
        & \textbf{28.264} & \textbf{335.999}
        & 4.979 & 4.022 & 5.424 & \textbf{9.422}
        & \textbf{0.148} & \textbf{0.907} & \textbf{7.916}
        & \textbf{8.461} & \textbf{9.415} & \textbf{8.727} \\
        \arrayrulecolor{black!20}\midrule\arrayrulecolor{black}
        OmniAvatar & \xmark
        & 35.124 & 478.861 & 4.944 & 3.828 & \textbf{5.760} & 4.907
        & 0.219 & 0.732 & 6.335 & 7.996 & 9.340 & 7.065 \\
        OmniAvatar+Ours & \cmark
        & \textbf{21.824} & \textbf{321.711}
        & \textbf{4.954} & \textbf{3.840} & 5.486
        & \cellcolor{black!10}\textbf{4.749}
        & \textbf{0.096}
        & \cellcolor{black!10}\textbf{0.972}
        & \cellcolor{black!10}\textbf{8.784}
        & \textbf{8.563} & \textbf{9.474} & \textbf{9.249} \\
        \arrayrulecolor{black!20}\midrule\arrayrulecolor{black}
        InfiniteTalk & \xmark
        & 36.881 & 420.856 & 4.878 & 3.756
        & \cellcolor{black!10}\textbf{8.009} & \textbf{5.970}
        & 0.226 & 0.786 & 6.857 & 8.018 & 9.394 & 7.302 \\
        InfiniteTalk+Ours & \cmark
        & \textbf{24.725} & \cellcolor{black!10}\textbf{271.651}
        & \textbf{4.881} & \textbf{3.766} & 7.835 & 6.058
        & \textbf{0.090} & \textbf{0.937} & \textbf{8.553}
        & \textbf{8.479} & \textbf{9.555} & \textbf{8.955} \\
        \bottomrule
    \end{tabular}
    }
    \caption{
        Unified comparison of generation quality, audio--visual
        synchronization, keyframe fidelity, and semantic action control.
        \cmark/\xmark indicates whether timestamped visual keyframes are
        supported.
        Boldface marks the better result within each native/Ours pair;
        gray shading marks the best result among all methods for each metric.
        Lower FID, FVD, Sync-D, and KF-LPIPS are better; higher values are
        better for all other metrics.
    }
    \label{tab:main_comparison}
\end{table*}

To preserve the reliable keyframe states of $\mathcal{V}^{\mathrm{p}}$
without directly inheriting its imperfect unconstrained content, we transfer
it into the avatar latent space as a sampling prior.

Let $\mathcal{E}_{\mathrm{vae}}$ denote the video encoder of the frozen avatar
model.
We first encode the pseudo-video into its clean latent representation:
\begin{equation}
    z^{\mathrm{p}}_0
    =
    \mathcal{E}_{\mathrm{vae}}
    \left(
        \mathcal{V}^{\mathrm{p}}
    \right).
    \label{eq:pseudo_video_encoding}
\end{equation}
Following the initialization principle of SDEdit~\cite{meng2022sdedit}, we
perturb this latent to an intermediate noise level along the linear path of
rectified flow:
\begin{equation}
    z_{t_s}
    =
    (1-t_s)z^{\mathrm{p}}_0
    +
    t_s\epsilon,
    \qquad
    \epsilon\sim\mathcal{N}(0,\mathbf{I}),
    \label{eq:prior_initialization}
\end{equation}
where $t_s\in(0,1]$ denotes the selected initial time.

\begin{figure}[t]
    \centering
    \includegraphics[width=0.98\columnwidth]{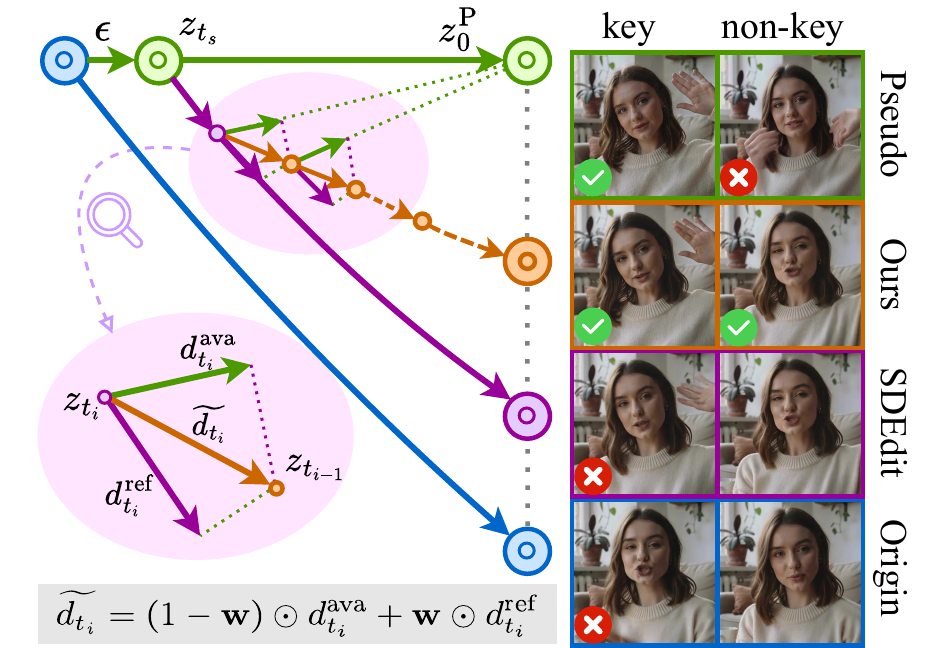}
    \caption{Keyframe-Anchored Directional Sampling in KFCAvatar. SDEdit starts from
    $z_{t_s}$ but may drift from the clean prior endpoint
    $z_0^{\mathrm{p}}$; ours adds a keyframe-localized reference direction
    toward it, anchoring keyframes without constraining non-key positions.
    For clarity, $d_{t_i}$ denotes the geometric denoising direction, which is
    opposite to the velocity $v_{t_i}$ used in our formulation.}
    \label{fig:localized_sampling}
\end{figure}

The noised prior provides a structurally aligned starting point for generation.
However, as shown by the SDEdit trajectory in
Figure~\ref{fig:localized_sampling}, subsequent native denoising may drift from
the clean prior endpoint and lose the keyframe anchors. We therefore introduce
a localized directional correction around the specified keyframes.

At denoising step $i$, let
\begin{equation}
    v_{t_i}^{\mathrm{ava}}
    =
    v_{\theta}
    \left(
        z_{t_i},
        t_i;
        I_0,A,T
    \right)
    \label{eq:avatar_velocity}
\end{equation}
denote the native velocity predicted by the frozen audio-driven avatar model.
Consistent with this linear path, we construct a reference velocity whose
clean endpoint is the pseudo-video latent:
\begin{equation}
    v_{t_i}^{\mathrm{ref}}
    =
    \frac{
        z_{t_i}-z^{\mathrm{p}}_0
    }{
        t_i
    }.
    \label{eq:reference_velocity}
\end{equation}
Together with the decreasing denoising schedule, this velocity directs the
current latent toward $z^{\mathrm{p}}_0$.
It is computed directly from the current latent and the clean pseudo-video
endpoint, without constructing or maintaining an additional reference
denoising trajectory.

To confine the reference velocity to reliable visual anchors while giving the
avatar model sufficient freedom to synthesize natural and coherent transitions
at the remaining frames, we construct a keyframe-centered frame-wise temporal
weight
\begin{equation}
    \mathbf{w}
    =
    \left[
        w_0,\ldots,w_{L-1}
    \right],
    w_\ell
    =
    \max_{k=1,\ldots,K}
    \kappa
    \left(
        |\ell-\bar{\tau}_k|
    \right),
    \label{eq:temporal_weight}
\end{equation}
where $L$ is the temporally compressed video length, $\bar{\tau}_k$ is the
latent index corresponding to the original keyframe timestamp $\tau_k$. 
$\kappa(\cdot)$ is a truncated Gaussian temporal kernel that
monotonically decreases with temporal distance, satisfies $\kappa(0)=1$, and
is set to zero outside a predefined neighborhood. The reference weight
therefore reaches one at each target timestamp, decays smoothly over its
surrounding frames, and vanishes in unconstrained regions.

While $\mathbf{w}$ localizes correction along the video timeline, the
correction need not remain active throughout denoising.
To leave later detail refinement undisturbed, we activate it only during the
structure-forming denoising steps, denoted by
$\mathcal{S}_{\mathrm{corr}}$.
The native and reference velocities are then combined as:
\begin{equation}
    \widetilde{v}_{t_i}
    =
    \begin{cases}
        (1-\mathbf{w})
        \odot
        v_{t_i}^{\mathrm{ava}}
        +
        \mathbf{w}
        \odot
        v_{t_i}^{\mathrm{ref}},
        &
        i\in\mathcal{S}_{\mathrm{corr}},
        \\[4pt]
        v_{t_i}^{\mathrm{ava}},
        &
        i\notin\mathcal{S}_{\mathrm{corr}}.
    \end{cases}
    \label{eq:velocity_mixing}
\end{equation}

For adjacent time points $t_i>t_{i-1}$ in the decreasing denoising schedule,
the latent is updated as
\begin{equation}
    z_{t_{i-1}}
    =
    z_{t_i}
    +
    \left(
        t_{i-1}-t_i
    \right)
    \widetilde{v}_{t_i}.
    \label{eq:corrected_flow_update}
\end{equation}
The reference velocity is thus used only near the designated keyframes and
during structural denoising.
All remaining temporal locations and denoising steps follow the native avatar
velocity, retaining natural audio-aligned motion and appearance refinement.
The procedure modifies only the sampling trajectory and requires no parameter
updates or per-sample optimization, enabling plug-and-play integration with
diverse audio-driven avatar backbones.

\section{Experiments}
\label{sec:experiments}

\begin{figure*}[t]
    \centering
    \includegraphics[width=\textwidth]{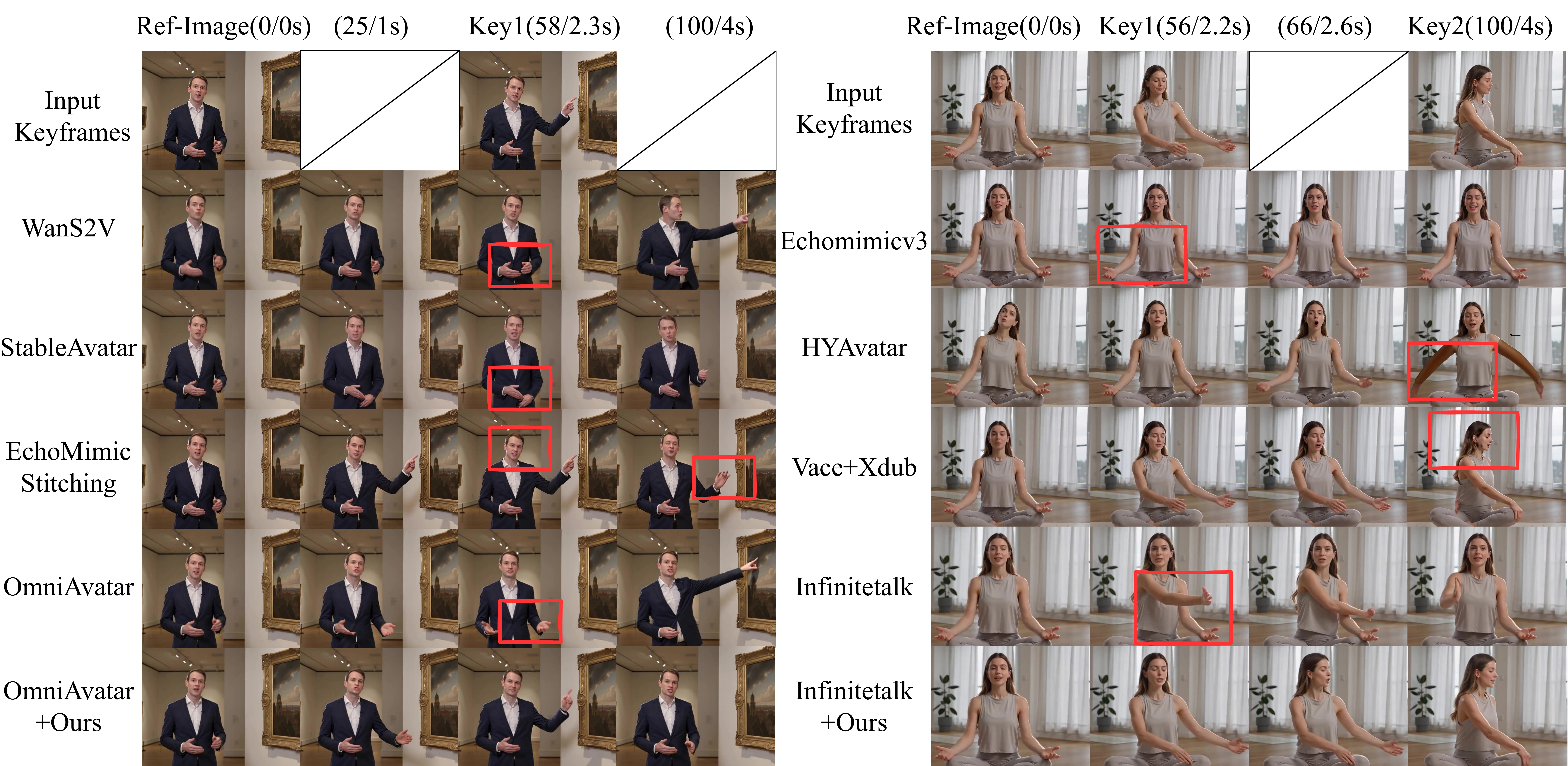}
    \caption{
        Qualitative comparisons on two representative timestamped actions.
        The input row shows the designated action keyframes, and red boxes
        highlight visible deviations from the target states.
        Across different avatar backbones, KFCAvatar more faithfully
        reproduces the specified poses while maintaining coherent appearance
        in the surrounding frames.
    }
    \label{fig:qualitative_results}
\end{figure*}

\subsection{Experimental Setup}
\paragraph{Evaluation benchmark.}

To evaluate timestamped keyframe-controlled co-speech avatar generation, we
construct a dedicated benchmark comprising 85 five-second silent human-action
videos generated by Kling and by Seedance~2.0~\cite{seedance2026seedance2}, each paired with a separately synthesized driving audio clip.
Each case provides an identity image, driving audio, a detailed text prompt,
and one to three timestamped target keyframes across diverse identities,
scenes, and body actions, while the full source video is retained only for
distribution-level evaluation.
Dataset construction details are deferred to the supplementary material.
\paragraph{Baselines.}

\textbf{Avatar baselines.}
We first compare against representative audio-driven avatar generators,
including Wan-S2V~\cite{gao2025wans2v},
HunyuanVideo-Avatar~\cite{chen2025hunyuanvideoavatar},
StableAvatar~\cite{tu2025stableavatar},
OmniAvatar~\cite{gan2025omniavatar},
InfiniteTalk~\cite{yang2025infinitetalk}, and
EchoMimicV3-Flash~\cite{meng2025echomimicv3}.
These models do not natively support sparse RGB keyframes specified at
arbitrary timestamps and must infer the requested actions and their temporal
locations from the text condition.
\textbf{Constructed baselines.}
To provide keyframe-aware comparisons, we construct two task-specific
baselines.
\emph{EchoMimicV3 Stitching} exploits the first--last-frame generation
capability of EchoMimicV3-Flash~\cite{meng2025echomimicv3}.
It treats the identity image and target keyframes as successive visual
anchors, generates the corresponding short video segments independently,
and concatenates them into the final sequence.
\emph{VACE+X-Dub} first generates a silent pseudo-video from our interpolated
pose sequence using VACE~\cite{jiang2025vace}, and then employs
X-Dub~\cite{he2025xdub}, a recent state-of-the-art visual dubbing model, for
audio-driven lip synchronization.
\textbf{Ours.} Finally, we apply our training-free framework to EchoMimicV3,
OmniAvatar, and
InfiniteTalk, forming matched comparisons between each original backbone and
its keyframe-controlled counterpart.
For a fair comparison, all methods use the same
detailed text prompts
specifying the target actions and timestamps, and run with 35 denoising steps.
\paragraph{Evaluation metrics.}
We evaluate distribution quality using FID~\cite{heusel2017ttur} and
FVD~\cite{unterthiner2018fvd}; visual quality using IQA and
ASE~\cite{wu2024qalign}; and audio--visual synchronization using Sync-C and
Sync-D~\cite{chung2017outoftime}.
To directly measure visual keyframe reproduction, we report Keyframe LPIPS
(KF-LPIPS)~\cite{zhang2018lpips}.
For each target keyframe, we average LPIPS over the eight-frame neighborhood
$\Omega_8(\tau_k)$ around its designated timestamp, and then average over all
keyframes in the case:
\begin{equation}
    \mathrm{KF\mbox{-}LPIPS}
    =
    \frac{1}{8K}
    \sum_{k=1}^{K}
    \sum_{n\in\Omega_8(\tau_k)}
    \operatorname{LPIPS}
    \left(
        V_n,I_k
    \right).
    \label{eq:kf_lpips}
\end{equation}
\textbf{Semantic evaluation.} For a fair semantic comparison across methods 
with and without visual keyframe inputs, we use
Qwen3.5-Plus to evaluate each generated video solely against its text prompt.
Action Occurrence (AO) is reported as an occurrence rate (from 0 to 1), while
Action Quality (AQ), Transition Naturalness (TN), Hand/Limb Clarity (HC), and
Temporal Correctness (TC) are scored from 0 to 10.
Each case is evaluated five times, and the results are averaged.
The complete evaluation framework is provided in the supplementary material.
\subsection{Comparison with State-of-the-Art Methods}
\label{sec:sota_comparison}

\paragraph{Quantitative results.}
Table~\ref{tab:main_comparison} compares generation quality,
audio--visual synchronization, keyframe fidelity, and semantic action control.
Across all three backbones, KFCAvatar consistently improves keyframe fidelity,
action execution, and temporal correctness while maintaining visual quality
and audio--visual synchronization. These consistent gains further support 
timestamped keyframes as an effective interface for specifying 
both action content and timing beyond text conditions alone.
For OmniAvatar, KF-LPIPS drops from 0.219 to 0.096 and temporal correctness
rises from 7.065 to 9.249. FVD also decreases across all three backbones,
with InfiniteTalk+Ours achieving the lowest FVD (271.651) in the comparison.
Although the constructed baselines closely
reproduce target keyframes through direct conditioning, their weaker speech
synchronization highlights the stronger overall balance achieved by KFCAvatar.

\paragraph{Qualitative results.}
Figure~\ref{fig:qualitative_results} shows that text-guided avatar models often
miss the specified pose or timing, whereas the constructed baselines approach
the visual anchors but retain visible hand or facial artifacts. Across both
single- and multi-keyframe examples, KFCAvatar reproduces the designated
actions at the requested moments while preserving coherent intermediate
motion. Additional motion and lip-synchronization comparisons are provided in
the supplementary material.

\subsection{Ablation Studies}
\label{sec:ablation}

\begin{figure}[t]
    \centering
    \includegraphics[width=\columnwidth]{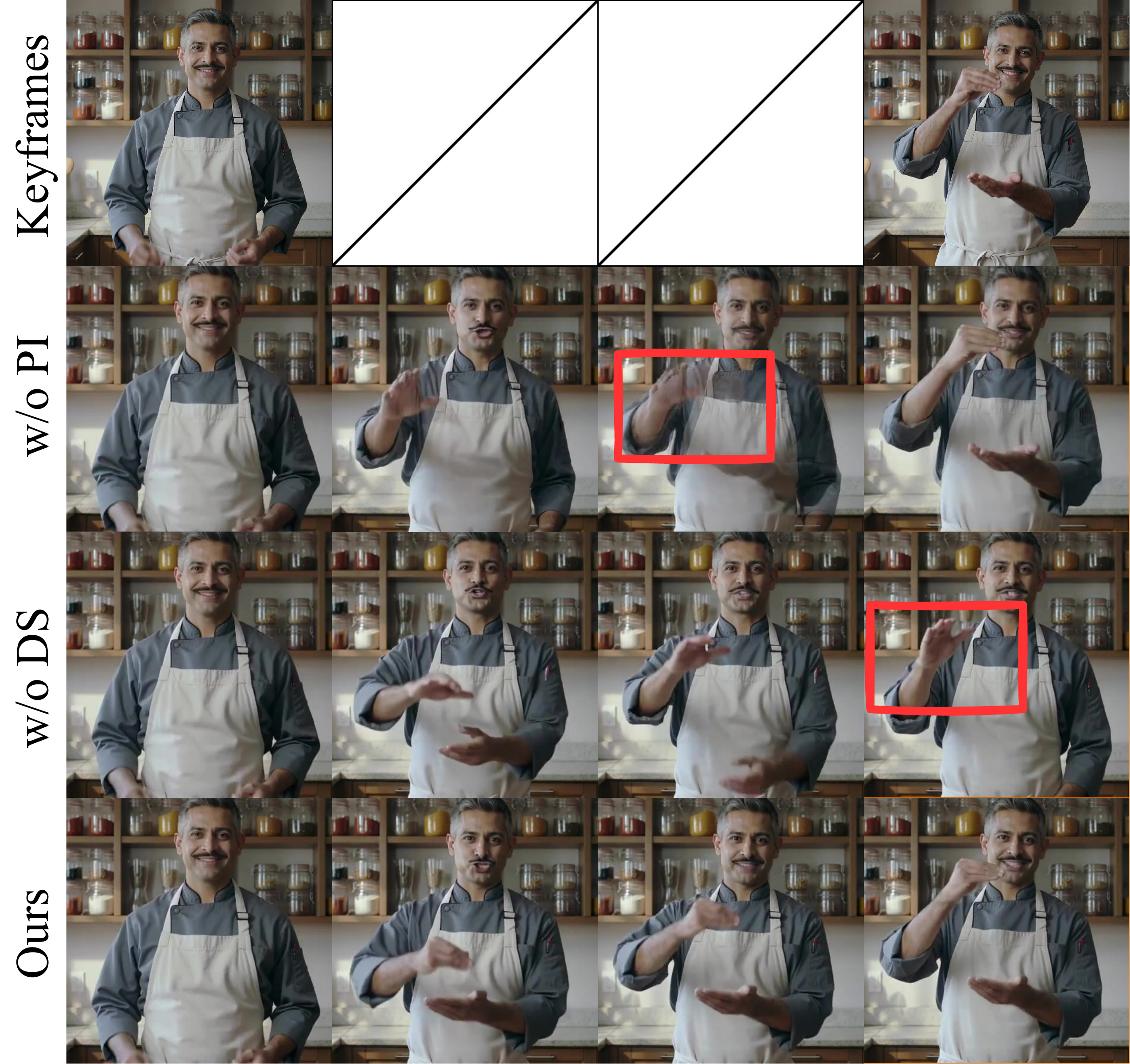}
    \caption{
        Qualitative ablation. From top to bottom, the rows show the variants
        without prior initialization, without directional sampling, and our
        full model. The full model achieves the best action fidelity and
        temporal coherence.
    }
    \label{fig:qualitative_ablation}
\end{figure}

Ablations on InfiniteTalk (Table~\ref{tab:ablation} and
Figure~\ref{fig:qualitative_ablation}) show that removing either prior
initialization or directional sampling degrades generation quality and
keyframe fidelity. Without prior initialization, the mismatch between the
sampling trajectory and the prior causes overlapping structures and visual
artifacts. Without directional sampling, native denoising drifts from the prior
and fails to reproduce the designated keyframes. Adding directional sampling
to the prior-initialized variant lowers KF-LPIPS from 0.144 to 0.090. Adding
prior initialization to the variant with directional sampling lowers FVD
from 327.119 to 271.651. The full model combines a prior-aligned starting
point with guidance toward the target states during structural denoising.

\begin{table}[t]
    \centering
    {
    \setlength{\tabcolsep}{1.4pt}
    \begin{tabular}{@{}lcccccc@{}}
        \toprule
        Variant
        & CSIM$\uparrow$ & FID$\downarrow$ & FVD$\downarrow$
        & KF-LPIPS$\downarrow$ & IQA$\uparrow$ & ASE$\uparrow$ \\
        \midrule
        w/o PI
        & 0.711 & 26.519 & 327.119 & 0.093 & 4.859 & 3.741 \\
        w/o DS
        & \textbf{0.739} & 28.157 & 308.655 & 0.144 & 4.878 & 3.763 \\
        Ours
        & 0.737 & \textbf{24.725} & \textbf{271.651}
        & \textbf{0.090} & \textbf{4.881} & \textbf{3.766} \\
        \bottomrule
    \end{tabular}
    }
    \caption{
        Quantitative ablation of prior initialization (PI) and directional
        sampling (DS). The best result in each column is shown in bold.
    }
    \label{tab:ablation}
\end{table}

\begin{figure}[t]
    \centering
    \includegraphics[width=\columnwidth]{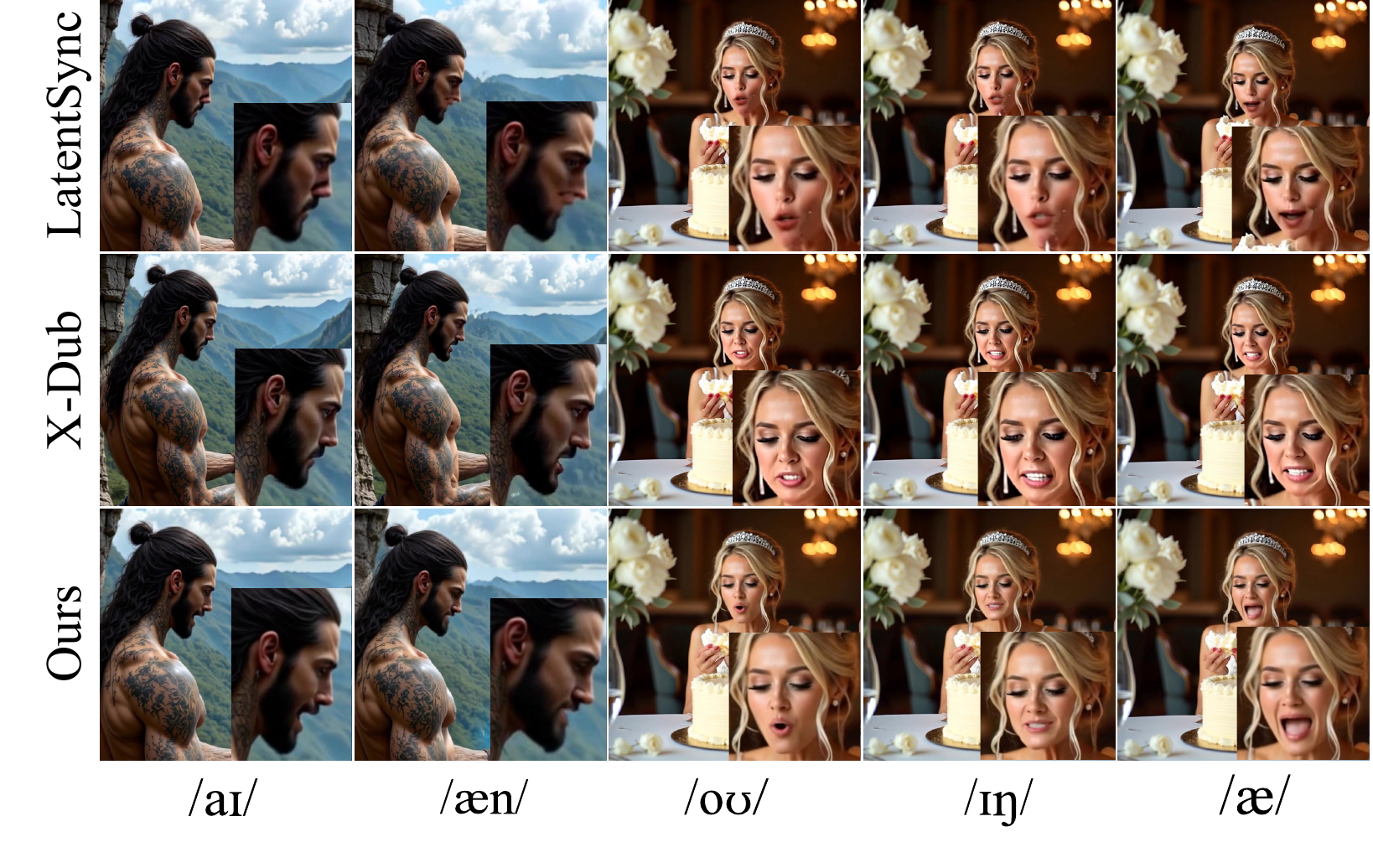}
    \caption{
        Qualitative comparison on the AIGC-LipSync Benchmark using
        OmniAvatar as the audio-driven backbone.
    }
    \label{fig:visual_dubbing}
\end{figure}

\section{Discussion}
\label{sec:discussion}

\subsection{Beyond Sparse Keyframes}
\label{sec:beyond_keyframes}

Although KFCAvatar is introduced for timestamped sparse keyframes, its
prior-transfer mechanism only requires a temporally aligned video prior
carrying the desired constraints, regardless of how the prior is obtained.
For example, key video clips can be connected by interpolating poses only
between the clips, while a complete pose sequence can be converted into a
full video prior using a pose-to-video model. By decoupling prior construction
from prior transfer, KFCAvatar can flexibly adopt different prior
constructors and accommodate different forms of visual priors.

To demonstrate this flexibility, we consider a task with a dense 
visual prior: \emph{video dubbing}. Given a
source video $\mathcal{V}^{\mathrm{src}}$ and new driving audio $A$, the task aims to
preserve the visual content and motion of the source while regenerating lip
movements aligned with the new audio. It can be viewed as the dense limit of
timestamped keyframe control, where every source frame is a keyframe. We
therefore bypass pose interpolation, directly set
$\mathcal{V}^{\mathrm{p}}=\mathcal{V}^{\mathrm{src}}$, and apply the subsequent prior-transfer
procedure, treating every frame as a keyframe during directional sampling.

Figure~\ref{fig:visual_dubbing} shows qualitative results on the
AIGC-LipSync Benchmark~\cite{peng2025omnisync}, using OmniAvatar as the
audio-driven backbone. We compare with two dedicated video-dubbing methods:
the representative mouth-mask-based LatentSync~\cite{li2024latentsync} and the
recent mask-free X-Dub~\cite{he2025xdub}. For profile faces and scenes with
complex occlusions, our method produces lip movements that are more consistent
with the target audio. These gains arise from our full-frame formulation:
rather than extracting a mouth mask or cropping the head region, we use the
complete source video as the visual prior and edit it jointly. This provides a
highly compatible solution for video dubbing and unifies avatar generation and
lip synchronization within the same framework.

Overall, decoupling visual-prior construction from audio-driven generation
allows KFCAvatar to accommodate diverse visual-control priors through a common
transfer interface, including sparse keyframes, dense reference clips, and
mixed sparse--dense constraints. Additional results are provided in the
supplementary material.

\subsection{Limitations}
KFCAvatar constructs its pseudo-video prior through 2D pose interpolation,
which may yield inaccurate or physically implausible initial trajectories.
Future work could use 3D skeletal interpolation to better respect human
kinematic priors. Moreover, as a training-free framework, KFCAvatar is bounded by
the generation quality of its underlying avatar backbone.

\section{Conclusion}
\label{sec:conclusion}
We introduced timestamped keyframe-controlled co-speech avatar generation and KFCAvatar, a training-free framework that constructs a Pose-Interpolated Pseudo-Video Prior and transfers its constraints to frozen audio-driven avatar models through Keyframe-Anchored Directional Sampling. On a dedicated benchmark, KFCAvatar improves keyframe control across three representative backbones while preserving visual quality and lip synchronization.

\bibliography{aaai2027}

\twocolumn[{%
    \vspace*{0.625in}%
    \centering
    {\LARGE\bfseries Supplementary Material\par}%
    \vspace{1em}%
}]

\setcounter{section}{0}
\setcounter{equation}{0}
\setcounter{table}{0}
\setcounter{figure}{0}

\section{Experimental Configuration}
\label{sec:supp_configuration}

\paragraph{Timestamp mapping.}
The video VAEs use first-frame-preserving $4\times$ temporal compression.
The zero-based frame index $\tau_k$ maps to the latent index
\[
    \bar{\tau}_k=\left\lceil\frac{\tau_k}{4}\right\rceil.
\]
At 25 frames per second, frame $\tau_k$ is at $\tau_k/25$ seconds.

\paragraph{Temporal kernel.}
In Eq.~\eqref{eq:temporal_weight}, the distance from latent position $\ell$
to a keyframe anchor is $d=|\ell-\bar{\tau}_k|$. The kernel is
\[
    \kappa(d)=
    \begin{cases}
        \exp\!\left(-d^2/(2\sigma^2)\right), & d\le R,\\
        0, & d>R,
    \end{cases}
\]
with standard deviation $\sigma=2$ and cutoff radius $R=4$, both in latent
positions. The window covers up to nine latent positions per anchor.

\paragraph{Guidance schedule.}
All three backbones use a 35-step schedule. Directional correction is active
on zero-based steps $[6,20)$ for InfiniteTalk and $[5,20)$ for OmniAvatar
and EchoMimicV3-Flash.

\section{Ablation Results}
\label{sec:supp_ablation}

\subsection{Guidance Start Step}

We use InfiniteTalk on the 85 benchmark cases and vary the start step
$s\in\{2,6,18\}$ of the 35-step schedule. Each run starts from the prior
noised to scheduler time $t_s$ and applies directional correction over
$[s,20)$. We keep the other sampling settings fixed. In
Table~\ref{tab:supp_ablation}, the default step 6 gives the best Sync-C,
Sync-D, BDJ, and Dynamic among the three settings.

HC rates hand and limb clarity near the action peak, and BDJ (Boundary
Discontinuity / Blend Jump) rates abrupt transitions at action boundaries.
Dynamic is the fraction of clips classified as dynamic by VBench using
optical flow.

\smallskip
\begingroup
    \centering
    \footnotesize
    \setlength{\tabcolsep}{3pt}
    \begin{tabular*}{\columnwidth}{@{\extracolsep{\fill}}lccccc@{}}
        \toprule
        Setting
        & Sync-C$\uparrow$ & Sync-D$\downarrow$
        & HC$\uparrow$ & BDJ$\downarrow$ & Dynamic$\uparrow$ \\
        \midrule
        Start step 2
        & 7.672 & 6.185
        & 9.475 & 0.561 & 0.788 \\
        Start step 18
        & 7.097 & 6.422
        & \textbf{9.560} & 0.430 & 0.741 \\
        Ours (step 6)
        & \textbf{7.835} & \textbf{6.058}
        & 9.555 & \textbf{0.429} & \textbf{0.800} \\
        \bottomrule
    \end{tabular*}
    \captionof{table}{InfiniteTalk start-step ablation with correction
        ending before step 20. Bold indicates the best value in each column.}
    \label{tab:supp_ablation}
\endgroup

\newpage

\subsection{Latent Blending versus Directional Blending}

In an additional ablation on InfiniteTalk, we compare latent blending and
directional blending as two ways to inject the pseudo-video prior. Using the
keyframe-centered weights $\mathbf{w}$, the two formulations are
\begin{equation}
    \begin{aligned}
        z^{\mathrm{lat}}_{t_{i-1}}
        &= (1-\mathbf{w})\odot z^{\mathrm{ava}}_{t_{i-1}}
           +\mathbf{w}\odot q_{t_{i-1}},\\
        \widetilde{v}_{t_i}
        &= (1-\mathbf{w})\odot v^{\mathrm{ava}}_{t_i}
           +\mathbf{w}\odot v^{\mathrm{ref}}_{t_i}.
    \end{aligned}
    \label{eq:supp_blending_comparison}
\end{equation}
Latent blending combines the native avatar latent with the noised prior
$q_t=(1-t)z_0^{\mathrm{p}}+t\epsilon_{\mathrm{init}}$, where
$\epsilon_{\mathrm{init}}$ is the fixed noise sample from initialization.
Directional blending combines the native avatar velocity with the reference
velocity toward the clean prior (Eq.~\eqref{eq:reference_velocity}). We keep
the prior initialization, temporal weights, and correction interval $[6,20)$
fixed in this comparison.
Figures~\ref{fig:supp_latent_replace_1} and~\ref{fig:supp_latent_replace_2}
show examples of overlap and ghosting under latent blending and cleaner
transitions under directional blending.

\smallskip
\begingroup
    \centering
    \footnotesize
    \includegraphics[width=\columnwidth]{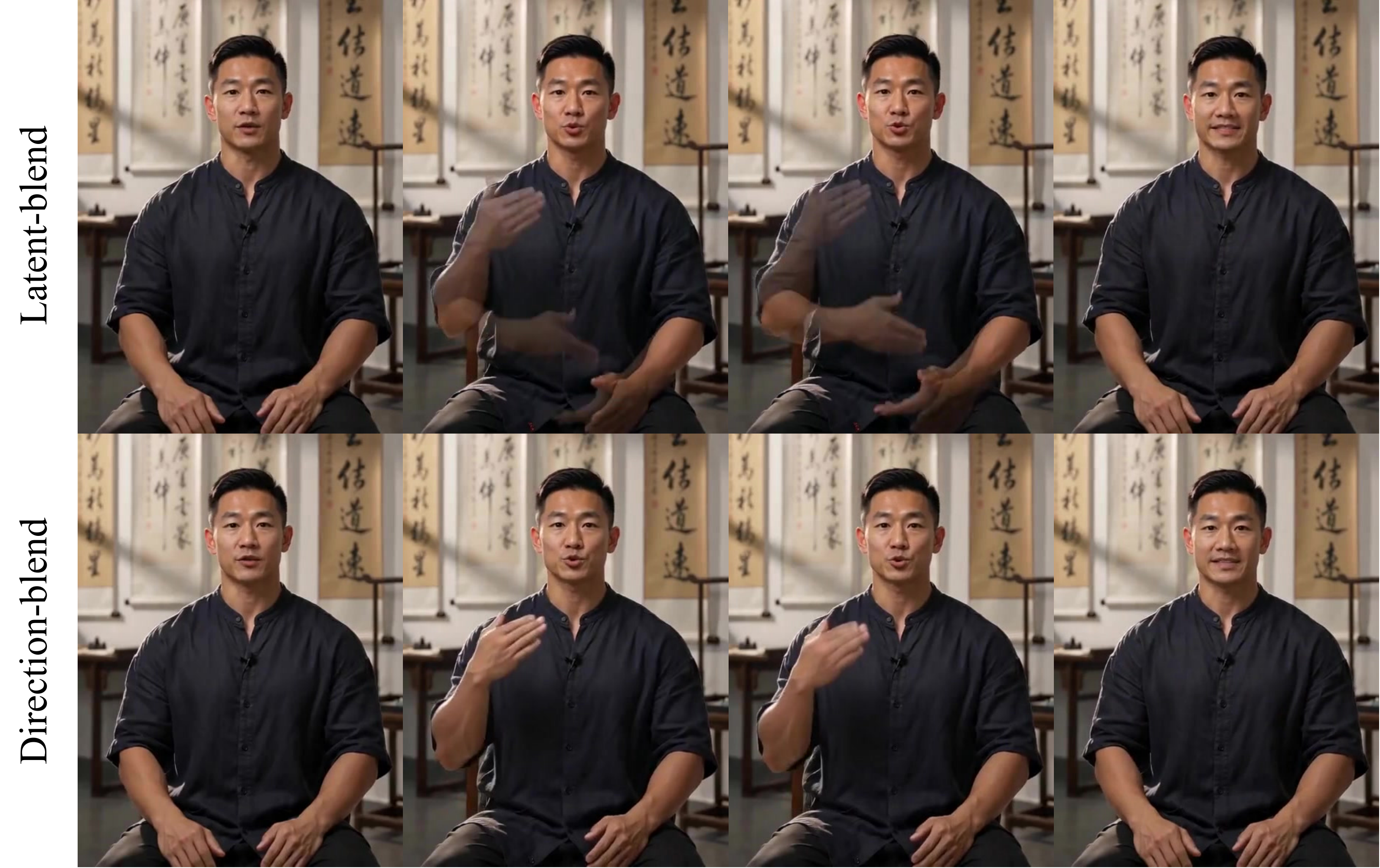}
    \captionof{figure}{
        Direct latent blending produces visible overlapping artifacts, whereas
        directional blending preserves a coherent transition around the guided
        region.
    }
    \label{fig:supp_latent_replace_1}

    \vspace{0.4em}
    \includegraphics[width=\columnwidth]{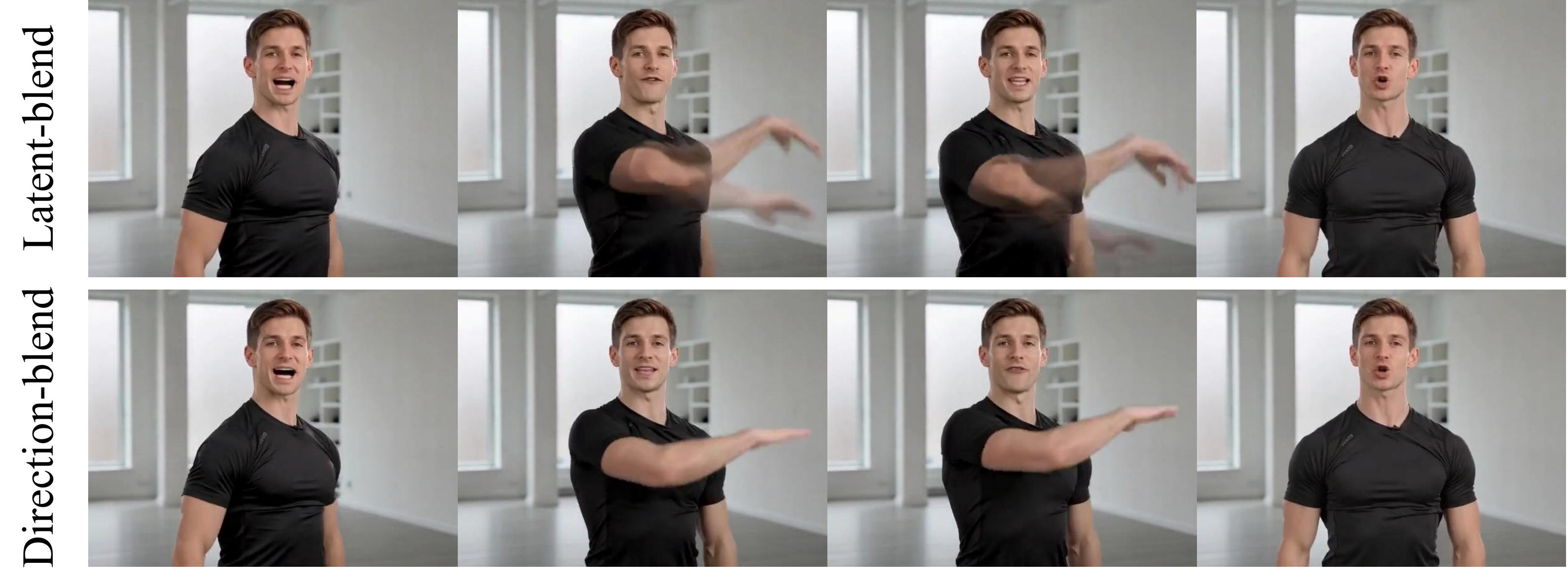}
    \captionof{figure}{
        An additional comparison showing overlap-like artifacts from hard latent
        injection but not from directional correction.
    }
    \label{fig:supp_latent_replace_2}
\endgroup

\clearpage

\section{Benchmark Construction Details}

We construct the benchmark using different models for text, video, and audio
generation. Speaking scenarios and action descriptions are created with the
assistance of Qwen3.7-Plus and ChatGPT. We then generate five-second 720p silent
videos using Kling~2.6 (\texttt{kling-v2-6}) and Seedance~2.0 Mini
(\texttt{doubao-seedance-2-0-mini-260615}). For each video, Qwen3.7-Plus produces
a matching English utterance and voice description, and Qwen3-TTS Voice Design
(\texttt{qwen3-tts-vd-realtime-2026-01-15}) synthesizes the corresponding
driving audio.

All generated text, videos, keyframes, and audio clips are manually inspected
and refined to ensure visual quality, accurate action descriptions, appropriate
keyframe selection, and consistent audio content. The resulting 85 cases are
organized into a unified format, with each case containing an identity image, a
five-second 24 kHz mono audio clip, a text description, and one to three
timestamped action keyframes. The complete source video is retained only for
distribution-level evaluation.

\section{Structured Prompts and Chunk-Wise Long-Video Generation}

For long-video generation, we retain the native chunk scheduler and audio
processing of each avatar backbone. In addition to the identity image, driving
audio, and base prompt $T$, the control input is represented as an ordered set
$\mathcal{C}=\{(\tau_k,I_k,a_k)\}_{k=1}^{K}$, where $\tau_k$ is a global
frame index, $I_k$ is its control keyframe, and $a_k$ is the corresponding
action prompt. Keeping these fields separate allows the same global control
plan to be assigned dynamically to different chunks.

For chunk $c$, let $[s_c,e_c)$ denote the global interval of newly generated
frames and let $o_c$ be the length of its retained prefix. We select only the
controls whose global indices lie in this interval and convert each selected
index to the chunk-relative coordinate
$\hat{\tau}_k=o_c+(\tau_k-s_c)$. The chunk prompt is constructed by appending
the selected action prompts to $T$ in temporal order, using ``and then'' as the
connector. Thus, the text condition describes only actions relevant to the
current chunk, while their exact temporal locations are specified separately
by the remapped indices and visual keyframes.

When a chunk contains at least one control, its local prompt, keyframes, and
indices are used to construct the Pose-Interpolated Pseudo-Video Prior, which
is then transferred to the avatar backbone through Keyframe-Anchored
Directional Sampling. If no control falls inside the chunk, prior construction
and control injection are skipped, and the chunk is generated by the native
avatar model using the base prompt. Consecutive chunks reuse the preceding
chunk's final frames as motion context. The first chunk is retained in full,
whereas the overlapping prefix of every later chunk is removed before
concatenation, avoiding duplicated boundaries. This procedure is summarized in
Algorithm~\ref{alg:chunkwise_generation}.

\begin{algorithm}[t]
\caption{Chunk-Wise Keyframe-Controlled Long-Video Generation}
\label{alg:chunkwise_generation}
\textbf{Input}: identity $I_0$, audio $A$, and base prompt $T$\\
\textbf{Controls}: $\mathcal{C}=\{(\tau_k,I_k,a_k)\}_{k=1}^{K}$\\
\textbf{Output}: generated video $\mathcal{V}$
\begin{algorithmic}[1]
\STATE Encode $A$ using the native audio processor
\STATE $\mathcal{V}\leftarrow\emptyset$; initialize prefix $P_0$ with $I_0$
\FOR{each native chunk $c$ with new-frame interval $[s_c,e_c)$}
    \STATE Obtain audio condition $A_c$ and prefix length $o_c$
    \STATE $\mathcal{K}_c\leftarrow\{k\mid s_c\leq\tau_k<e_c\}$
    \IF{$\mathcal{K}_c=\emptyset$}
        \STATE $V_c\leftarrow\mathrm{NativeAvatar}(P_c,A_c,T)$
    \ELSE
        \STATE Sort $\mathcal{K}_c$ by $\tau_k$
        \STATE $\hat{\tau}_k\leftarrow o_c+(\tau_k-s_c)$,
        $\forall k\in\mathcal{K}_c$
        \STATE $T_c\leftarrow T\oplus
        \mathrm{Join}(\{a_k\}_{k\in\mathcal{K}_c},
        \mbox{``and then''})$
        \STATE $V_c^{\mathrm{p}}\leftarrow
        \mathrm{BuildPrior}(P_c,\{(\hat{\tau}_k,I_k)\},T_c)$
        \STATE $V_c\leftarrow
        \mathrm{KFADS}(P_c,A_c,T_c,V_c^{\mathrm{p}},
        \{\hat{\tau}_k\})$
    \ENDIF
    \IF{$c=0$}
        \STATE Append $V_c$ to $\mathcal{V}$
    \ELSE
        \STATE Append $V_c[o_c{:}]$ to $\mathcal{V}$
    \ENDIF
    \STATE Set $P_{c+1}$ to the final overlap frames of $V_c$
\ENDFOR
\STATE \textbf{return} $\mathcal{V}$ trimmed to the target duration
\end{algorithmic}
\end{algorithm}

\section{Complete Evaluation Framework}

Research on large language models spans efficient inference and tool use~\cite{feng2025dress,feng2026two,yao2023react,feng2026taco}.
Model-based judging has also been applied to text and video generation~\cite{zheng2023judging,he2024videoscore}.
We use Qwen3.5-Plus to evaluate whether the generated videos follow the
specified actions and timestamps. For each target keyframe, we extract an
inclusive local window containing the 10 preceding frames, the keyframe, and
the 10 following frames, clipped at the video boundaries. Each window is
encoded at 10 FPS and supplied to Qwen as a separate short video together with
the scene description, target action, target timestamp, and corresponding
source-frame indices. For cases with multiple keyframes, the request contains
one local video for each target action in the same order as the annotations.

For each action, Qwen returns AO as a binary value and AQ, TN, and HC on a
0--10 scale. It also estimates the time at which the requested action is most
complete. We compute the absolute temporal error between this estimate and the
target timestamp, and map it to the TC score by piecewise-linear interpolation
through $(0.0,10)$, $(0.2,9)$, $(0.5,7)$, $(1.0,4)$, $(2.0,1)$, and
$(3.0,0)$, where the first coordinate is the error in seconds. TC is set to
zero when the action is not observed.

For each case, every metric is first averaged over all annotated keyframes and
all successful trials; AO is therefore the mean of the binary occurrence
decisions. The final benchmark value is then obtained by averaging the per-case
values equally over all successfully evaluated cases. Consequently, cases
containing more keyframes do not receive greater weight in the final benchmark
average.

\twocolumn[{%
    \centering
    \captionsetup{skip=4pt}%
    \includegraphics[width=\textwidth]{Figures/mixed-visual-priors-1.pdf}\par\smallskip
    \includegraphics[width=\textwidth]{Figures/mixed-visual-priors-2.pdf}%
    
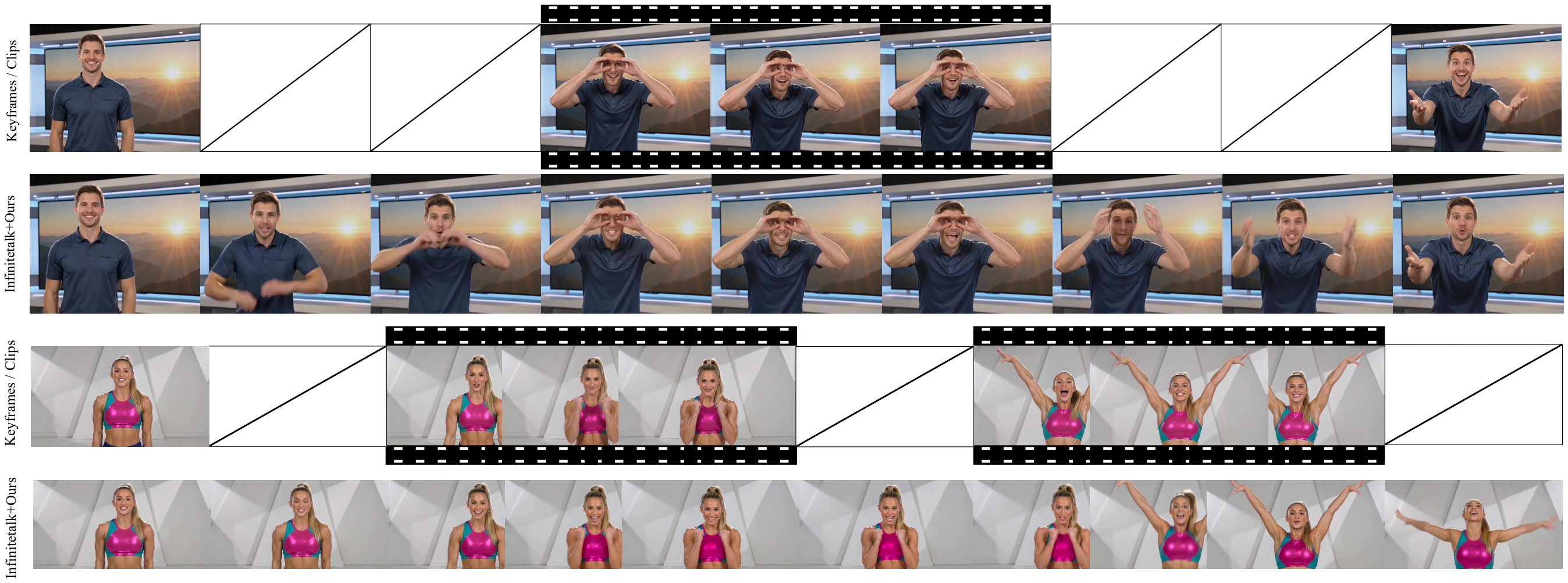
\captionof{figure}{Mixed visual priors combining timestamped keyframes and key clips.}%
    \label{fig:supp_mixed_priors}%
    \par\medskip
}]

The core prompt excerpt for the five metrics reported in the main paper is
reproduced below.

\begingroup
\small
\begin{verbatim}
You are an expert assessor for
ablation studies of talking-avatar
keyframe guidance. Evaluate only the
supplied video evidence. Do not assume
which method, parameter setting, or
ablation produced the video.

For each target action, first inspect
its corresponding video and write
concrete visual observations/evidence,
then assign all metric scores. Focus
only on what is visible inside that
action's own keyframe-neighborhood
video.

1. AO, Action Occurrence,
   integer 0 or 1
- 1: a discernible attempt at the
  described action appears.
- 0: no discernible attempt appears.
- Be permissive about partial
  attempts, but do not confuse
  unrelated speaking motion with the
  requested action.

2. AQ, Action Quality, 0 to 10
- Judge body part, left/right side,
  direction, hand shape, amplitude,
  completeness, and semantic match.
- 10 perfect; 7 good with minor
  errors;
  4 partial/wrong detail; 1 barely
  related; 0 absent.
- If AO=0, AQ must be 0.

3. Temporal Correctness evidence
- Estimate where the requested pose
  or action is most complete inside
  the short video, then return the
  estimated peak time in original
  source seconds.
- Return null if AO=0 or no defensible
  peak can be localized.
- Explain whether the observed peak
  is early, near, or late relative to
  the target timestamp. Do not
  calculate the temporal score.

4. TN, Transition Naturalness, 0 to 10
- Judge the local transition,
  including smoothness, plausible
  speed, freezing, abrupt pose jumps,
  jitter, and repeated motion.
- 10 fluid and human-like; 7 mostly
  smooth; 4 visibly unnatural;
  1 severe
  stutter/teleportation; 0 incoherent.

5. HC, Hand/Limb Clarity, 0 to 10
- Judge visible hands and limbs near
  the action peak.
- Consider blur, trails, merged,
  extra, or missing fingers,
  malformed anatomy, implausible
  wrist/elbow geometry, floating
  limbs, and occlusion artifacts.
- Do not assign 0 merely because
  hands are naturally occluded.
  Explain what is and is not visible.

Return one valid JSON object with one
action object per target, in the
original order. Provide visible
evidence and metric-specific reasoning
before each numeric score. AO=0 implies
AQ=0 and a null estimated peak time.
\end{verbatim}
\endgroup

\section{Additional Results with Diverse Visual Priors}

We further demonstrate that the same prior-transfer mechanism can accommodate
dense and mixed sparse--dense visual priors by changing only the construction
of the prior and its temporal anchors.

\subsection{Dense Visual Prior: Video Dubbing}

Figure~\ref{fig:supp_video_dubbing} presents additional video-dubbing results.
Given a source video $\mathcal{V}^{\mathrm{src}}$, we directly set
$\mathcal{V}^{\mathrm{p}}=\mathcal{V}^{\mathrm{src}}$ and treat every frame as
a temporal anchor, bypassing pose interpolation and prior generation. Because
video dubbing is expected to change only the lip movements, we use a later,
lower-noise starting point $t_s$ along the denoising trajectory. This keeps the
initialization closer to the clean source-video latent, thereby preserving the
original appearance, motion, and scene content to a greater extent while the
audio-driven backbone regenerates lip movements for the new audio.

\subsection{Mixed Sparse--Dense Visual Priors}

Figure~\ref{fig:supp_mixed_priors} shows two examples of mixed visual priors.
A single control timeline may contain both isolated keyframes and short
key clips: the former anchor specific visual states at selected timestamps,
whereas the latter provide dense motion constraints over short intervals.

We describe the construction formally. In addition to the sparse keyframe set
$\mathcal{K}=\{(\tau_k,I_k)\}_{k=1}^{K}$, suppose the user provides $M$ key
clips. The $j$-th clip
$\mathcal{C}_j=\{C_{j,r}\}_{r=0}^{L_j-1}$ is placed on the output timeline at
$[s_j,e_j]$, where $e_j=s_j+L_j-1$. We extract a pose from every clip frame,
\begin{equation}
    R_{j,r}=\mathcal{E}_{\mathrm{pose}}(C_{j,r}),
    \qquad r=0,\ldots,L_j-1,
    \label{eq:supp_clip_pose}
\end{equation}
and retain the complete sequence
$\{R_{j,r}\}_{r=0}^{L_j-1}$ as a dense pose constraint. Thus, the motion inside
a key clip is not reconstructed by interpolating only its two endpoints.

Pose interpolation is applied only to the unconstrained intervals adjacent to
the clip. For clarity, consider a key clip $\mathcal{C}_j$ located between two
sparse pose anchors $(\tau_i,Q_i)$ and $(\tau_{i+1},Q_{i+1})$, with
$\tau_i<s_j\leq e_j<\tau_{i+1}$. Let
$\mathcal{I}_{\mathrm{pose}}(Q_a,Q_b;\lambda)$ denote pose-space interpolation
between two poses at normalized time $\lambda\in[0,1]$, and define
$\lambda_L(n)=(n-\tau_i)/(s_j-\tau_i)$ and
$\lambda_R(n)=(n-e_j)/(\tau_{i+1}-e_j)$. The local pose sequence is
constructed as
\begin{equation}
Q_n=
\begin{cases}
\mathcal{I}_{\mathrm{pose}}
\!\left(Q_i,R_{j,0};\lambda_L(n)\right),
& \tau_i<n<s_j,\\[8pt]
R_{j,n-s_j},
& s_j\leq n\leq e_j,\\[4pt]
\mathcal{I}_{\mathrm{pose}}
\!\left(R_{j,L_j-1},Q_{i+1};\lambda_R(n)\right),
& e_j<n<\tau_{i+1}.
\end{cases}
\label{eq:supp_mixed_pose}
\end{equation}
In other words, the pose before the clip is interpolated toward the clip's
first-frame pose, and the pose after the clip is interpolated from the clip's
last-frame pose toward the next sparse anchor. The same rule is applied to
every unconstrained gap; its two boundaries may be sparse keyframes, clip
boundaries, or the identity pose at frame zero.

\newpage

We use the same whole-body interpolator as in the sparse setting: body pose
is reconstructed from root-referenced limb-angle interpolation, hands are interpolated in
wrist-relative polar coordinates, and facial landmarks are interpolated
coordinate-wise.

The RGB control set supplied to the pose-conditioned prior generator is the
union of the original sparse keyframes and all frames of the key clips:
\begin{equation}
    \mathcal{K}^{\mathrm{mix}}
    =
    \mathcal{K}
    \cup
    \bigcup_{j=1}^{M}
    \left\{(s_j+r,C_{j,r})\right\}_{r=0}^{L_j-1}.
    \label{eq:supp_mixed_controls}
\end{equation}
Together with the piecewise-completed pose sequence in
Eq.~\eqref{eq:supp_mixed_pose}, these controls produce a unified video prior
that preserves the dense motion inside each clip and fills only the surrounding
gaps. For prior transfer, the temporal anchor set is likewise extended from the
sparse timestamps to
\begin{equation}
    \mathcal{T}^{\mathrm{mix}}
    =
    \{\tau_k\}_{k=1}^{K}
    \cup
    \bigcup_{j=1}^{M}\{s_j,\ldots,e_j\}.
    \label{eq:supp_mixed_timestamps}
\end{equation}
Consequently, directional guidance remains localized around isolated
keyframes, while it becomes continuous over each key-clip interval. No model
parameters or additional training are required; only the construction of the
prior and temporal anchor set changes.

\noindent\begin{minipage}{\columnwidth}
    \centering
    \captionsetup{skip=4pt}
    \includegraphics[width=\columnwidth]{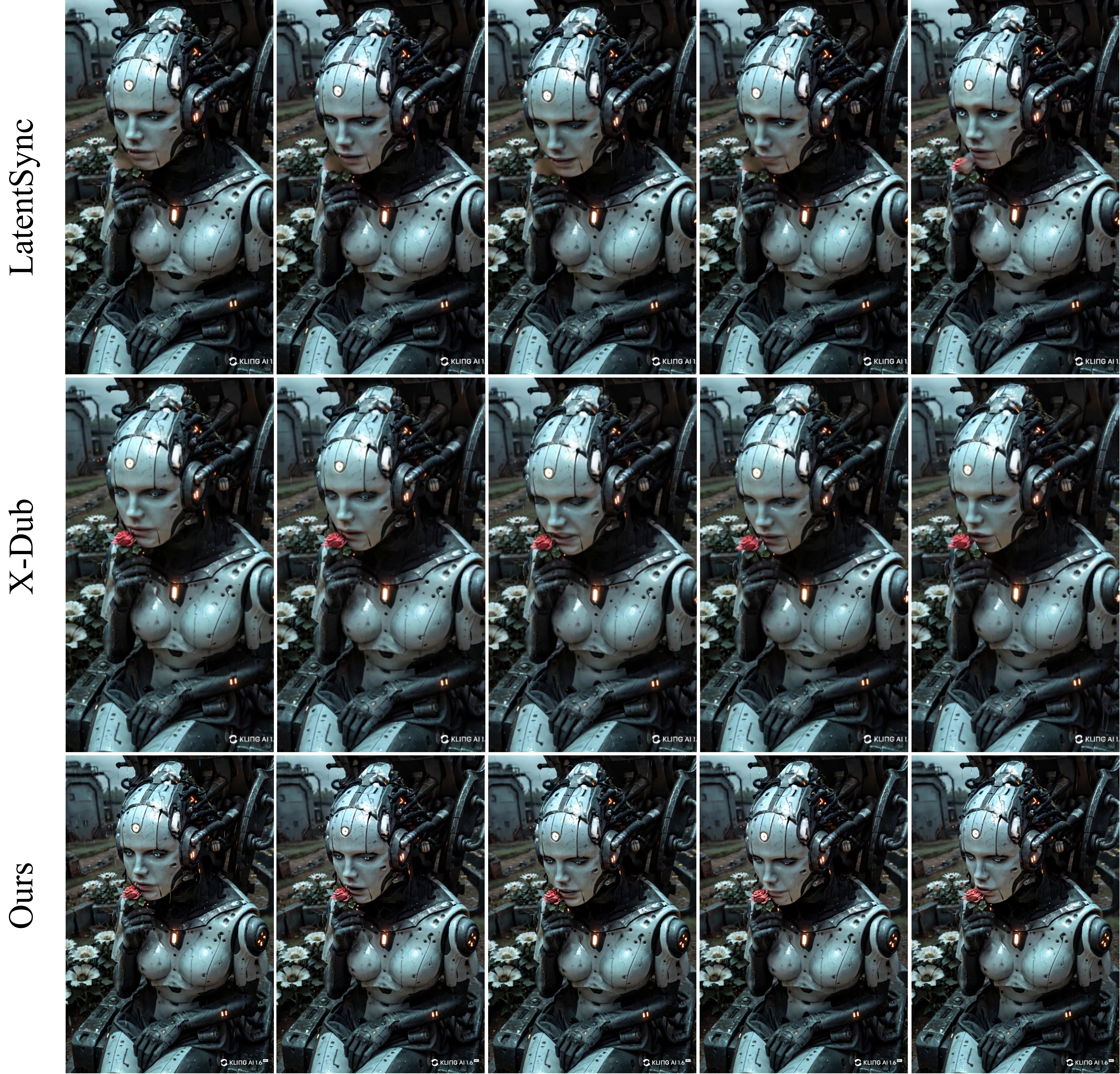}
    \captionof{figure}{Video dubbing with the full source video as a dense prior.}
    \label{fig:supp_video_dubbing}
\end{minipage}

\onecolumn
\section{Additional Motion and Lip-Synchronization Comparisons}

\begingroup
    \centering
    \includegraphics[width=\textwidth]{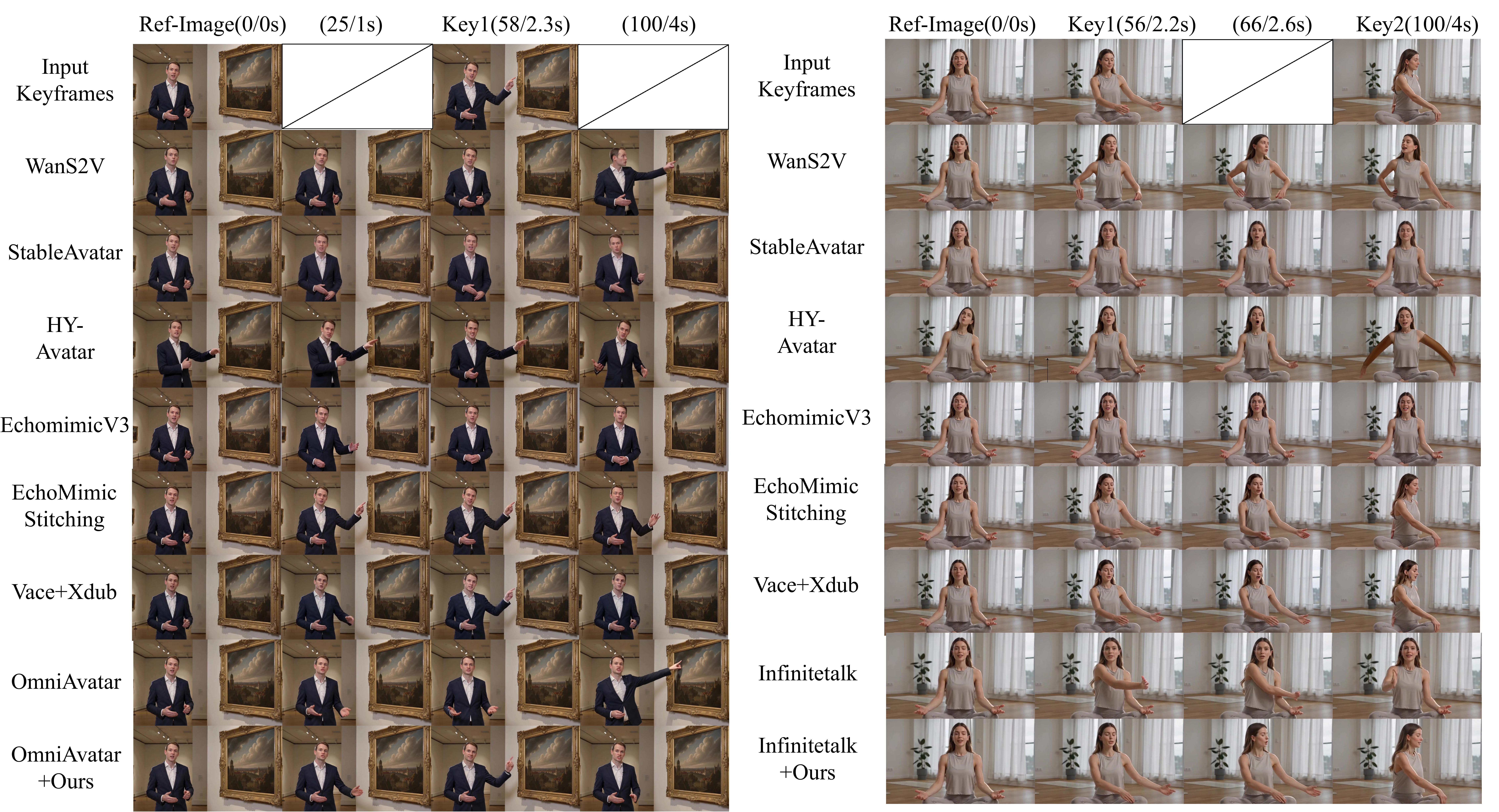}
    \captionof{figure}{
        Additional timestamped action-control comparisons: object-directed
        pointing during a presentation and designated instructional actions by
        a tutor.
    }
    \label{fig:supp_main_1}
    \vspace{0.2em}

    \includegraphics[width=\textwidth]{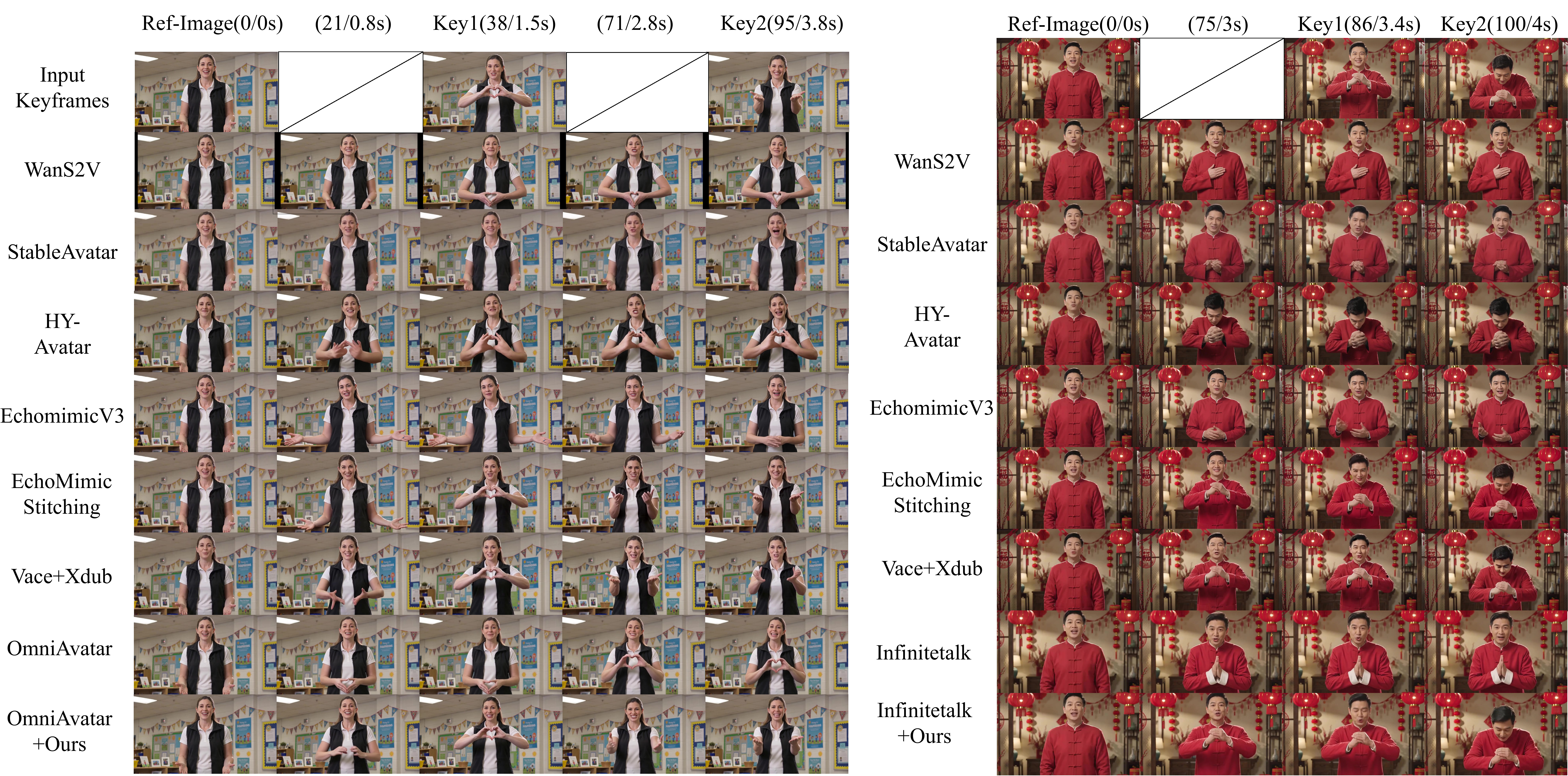}
    \captionof{figure}{
        Additional timestamped gesture comparisons: a heart-shaped hand gesture
        and a traditional clasped-hands bow.
    }
    \label{fig:supp_main_2}
\endgroup

\end{document}